\documentclass[10pt,twocolumn,letterpaper]{article}

\usepackage[pagenumbers]{cvpr}

\usepackage{algorithm}
\usepackage{algpseudocode}   %
\algrenewcommand\algorithmicrequire{\textbf{Input:}}
\algrenewcommand\algorithmicensure{\textbf{Output:}}
\makeatletter
\algnewcommand{\LineComment}[1]{\Statex \hskip\ALG@thistlm $\triangleright$ \textit{#1}}
\makeatother

\definecolor{cvprblue}{rgb}{0.21,0.49,0.74}
\usepackage[pagebackref,breaklinks,colorlinks,allcolors=cvprblue]{hyperref}

\title{Ontology-Guided Memory for Consequence-Aware \\ Visual Task Planning}

\author{%
  Wending Yan\textsuperscript{1}, Taiyu Jin\textsuperscript{1},
  Qisen Wang\textsuperscript{2}, Peilin Zong\textsuperscript{2},
  Kaihua Tang\textsuperscript{2,*}\\
  {\normalsize \textsuperscript{1}Southwest Jiaotong University
  \quad \textsuperscript{2}Tongji University}\\
  {\small \href{mailto:yan_wending@swjtu.edu.cn}{\nolinkurl{yan_wending@swjtu.edu.cn}},
  \href{mailto:yujin11673@my.swjtu.edu.cn}{\nolinkurl{yujin11673@my.swjtu.edu.cn}}}\\
  {\small
  \href{mailto:2450032@tongji.edu.cn}{\nolinkurl{2450032@tongji.edu.cn}},
  \href{mailto:2630553@tongji.edu.cn}{\nolinkurl{2630553@tongji.edu.cn}}}\\
  {\small \textsuperscript{*}Corresponding author: Kaihua Tang
  (\href{mailto:tangkaihua@tongji.edu.cn}{\nolinkurl{tangkaihua@tongji.edu.cn}})}%
}

\usepackage{float}
\begin{document}
\maketitle
\begin{abstract}

Agentic systems are increasingly used across diverse applications. Among them, memory-augmented agents can retrieve relevant past experience to guide subsequent decisions, yet recalling knowledge and experience does not ensure reliable reasoning about action consequences. 
We study this challenge in visually grounded, cost-sensitive planning tasks, where recognizing object categories does not imply understanding decision-relevant attributes, and accumulating experience does not guarantee appropriate transfer. 
Therefore, we propose Ontology-Guided Agent Memory (OntoGAME), which uses a shared ontology to correct visual attributes and index past plans and outcomes by object category and task conditions. Retrieved outcomes calibrate a cost proxy for iterative plan refinement and selection, while new execution outcomes are stored for reuse in later tasks. We also construct PackGAME, a physics-based benchmark with 138,240 configurations that require agents to trade off breakage and urgency-weighted delivery time under capacity constraints. In our experiments, OntoGAME outperforms all seven baselines, achieving a normalized batch score of 53.66\% compared with 48.17\% for Self-Refine using the same planning model. Iterative refinement further improves the normalized batch score by 2.27 percentage points over using the initial drafts. On our test set, visual attribute correction improves Qwen-VL-8B’s score by 13.56 percentage points. These findings show how a shared ontology-guided memory module connects experience recall to consequence-aware planning.

\end{abstract}    
\section{Introduction}
\label{sec:intro}

Large Language Model (LLM)-based agents have been applied to a wide range of tasks, including robotic navigation and embodied control~\cite{zhou2024navgpt,liang2023code,shah2023lm,huang2022inner,ahn2022can}. Central to these applications is visual task planning, these agents translate high-level goals into action sequences grounded in visual observations and can revise their plans in response to execution feedback~\cite{song2023llm,hu2025agentgen,xu2026roboagent,acharya2025agentic}. Memory modules further enables these planning agents to learn from past experience, improving subsequent decisions and task performance~\cite{kang2025memory,xu2026mem,shinn2023reflexion,zhao2024expel}.

\begin{figure}[!t]
    \centering
    \includegraphics[width=\linewidth]{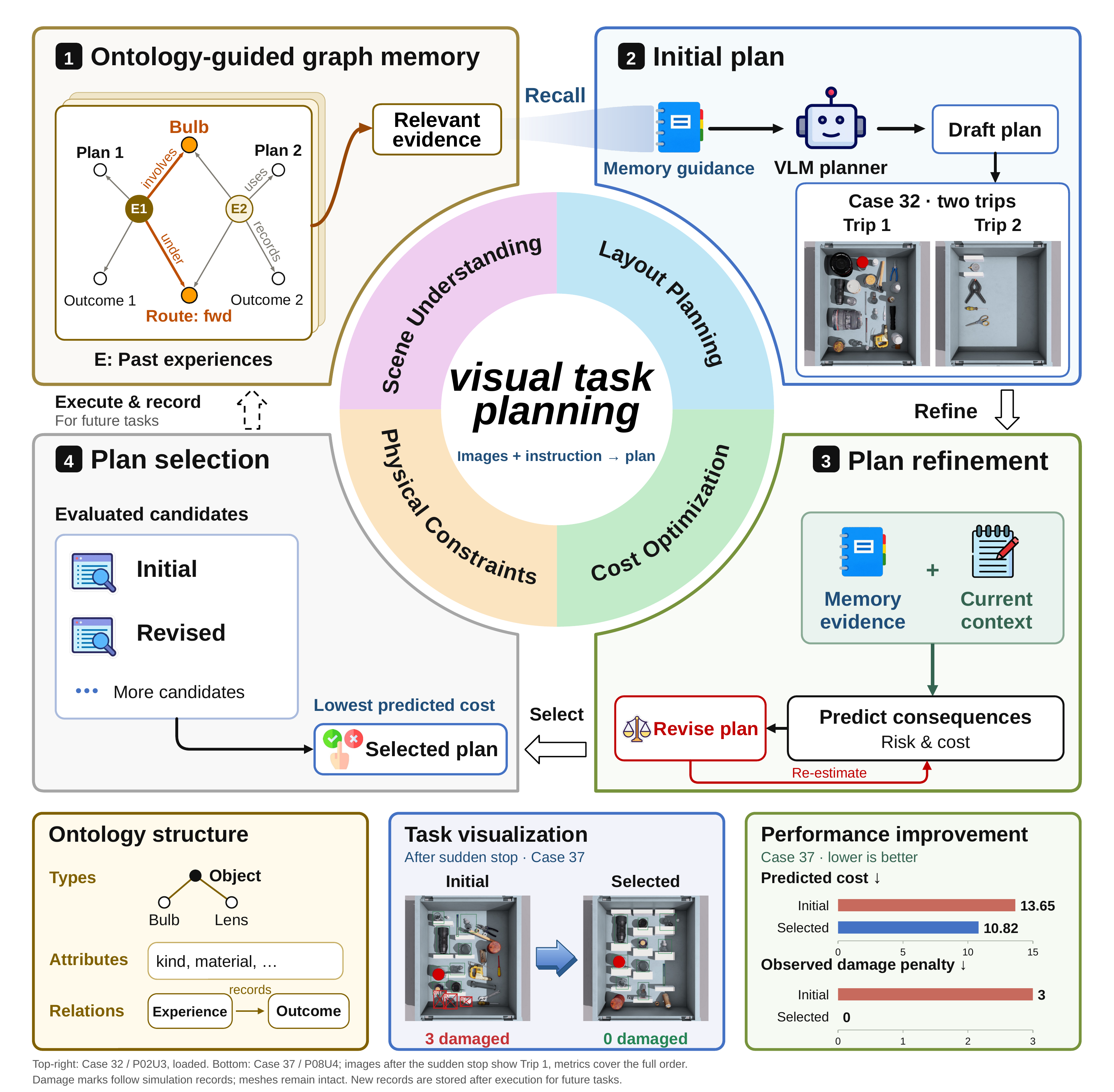}
    \caption{The proposed OntoGAME supports visual task planning through consequence prediction, iterative refinement, and plan selection, with execution outcomes recorded for future tasks.}
    \label{fig1:teaser}
\end{figure}

However, most existing memory modules for LLM agents only store past outcomes and retrieve relevant experiences~\cite{zheng2024synapse,zhao2024expel}, without explicitly supporting reasoning about the consequences of candidate actions. When limited to this role, memory mainly serves to select and compress historical context~\cite{packer2023memgpt}, and its benefits may diminish as context windows grow~\cite{li2024retrieval}. Beyond recalling what happened, memory should help agents anticipate what may happen under current conditions and use these predictions to guide their decisions. This is particularly important in visual task planning, where differences in object attributes, spatial relations, and physical constraints can change the risks, costs, and downstream outcomes of otherwise similar actions~\cite{gao2024physically,huang2023voxposer}. To bridge the gap between experience retrieval and reasoning about action consequences, we propose \textbf{Ontology-Guided Agent Memory (OntoGAME)} and an iterative refinement framework.

Ontologies have been widely adopted in knowledge engineering to support knowledge sharing and reuse~\cite{gruber1993translation,munn2013applied,guarino2009ontology}. An ontology explicitly defines the concepts in a domain, including their properties and relationships, and the constraints governing them. This shared structure allows knowledge from different cases to be expressed in comparable terms and interpreted consistently. These properties complement the strengths of LLM agents: while LLMs flexibly interpret visual observations and natural language instructions, ontologies provide an explicit structure for organizing experience and adapting to new situations.

To combine these complementary strengths, our OntoGAME framework uses an ontology to organize task knowledge and guide the LLM agent through iterative plan refinement, as illustrated in Figure~\ref{fig1:teaser}. Specifically, the agent first interprets visual observations and task instructions to formulate an initial plan. The proposed OntoGAME then represents the relevant objects, their properties and relationships, and task-specific conditions within the ontology. Using this structured knowledge, it checks whether the plan satisfies task requirements and estimates its cost. The resulting feedback guides the plan refinement. After execution, OntoGAME stores the observed outcome alongside the corresponding task conditions, enabling the agent to reuse this experience in subsequent tasks.

To evaluate OntoGAME, we introduce a physics-based benchmark, called PackGAME, for visual packing and transport planning. Given item images, a natural-language instruction, and a route condition, the agent assigns items to trips and determines the loading order, foam padding for fragile items, and travel speed for each trip. Under cargo capacity constraints, additional padding can reduce breakage risk while increasing delivery time if it requires extra trips. We execute submitted plans in the Isaac physics simulator and measure their execution cost as the sum of item-value-based breakage penalties and urgency-weighted delivery time. PackGAME comprises 138,240 task configurations formed by combining 40 order scenarios, 192 instruction variants, and 18 route conditions.

Our experiments demonstrate that OntoGAME outperforms all seven baselines, achieving a normalized batch score of 53.66\% versus 48.17\% for Self-Refine with the same planning model. On the planning test set, visual attribute correction enables Qwen-VL-8B to outperform the uncorrected Qwen-VL-32B by 5.73 points, suggesting that targeted correction can reduce reliance on larger perception models in compute-constrained industrial edge deployment scenarios.

Our contributions are threefold.
\begin{itemize}
    \item We introduce \textbf{OntoGAME}, which uses a shared ontology to correct visual attributes and retrieve past plans and observed outcomes by object category and task conditions for hierarchical retrieval.

    \item We develop a framework with a feedback loop that uses retrieved outcomes to calibrate breakage estimates for plan revision and selection, then writes the selected plan and its observed outcome back to memory.

    \item We construct \textbf{PackGAME}, a challenging physics-based benchmark of 138,240 visual packing and transport configurations that test how agents balance breakage risk against urgency-weighted delivery time under cargo capacity constraints.

\end{itemize}

\section{Related Work}
\label{sec:related}

\begin{figure}[!t]
\centering
\includegraphics[width=\columnwidth]{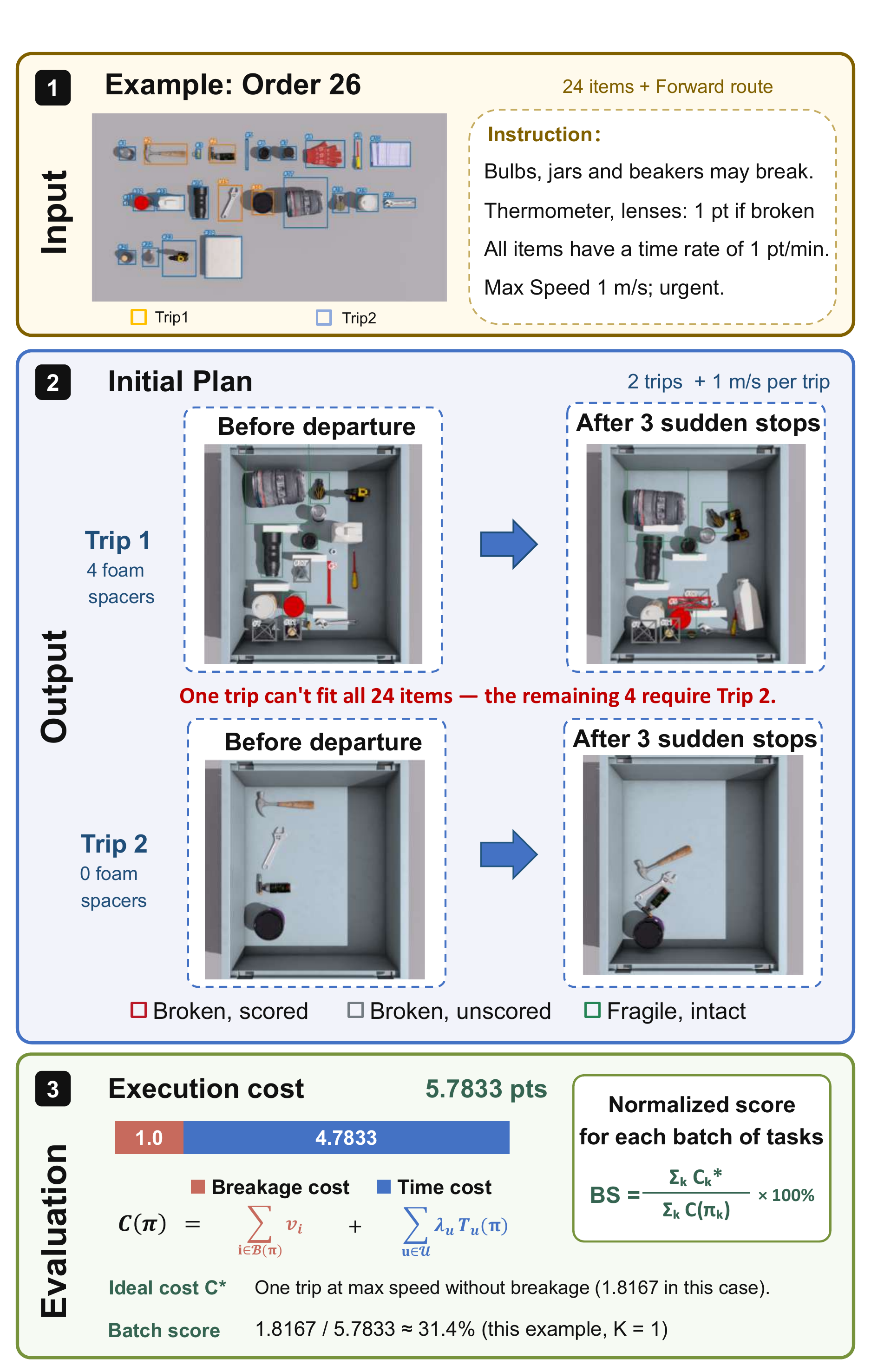}
\caption{An example of the proposed benchmark: given item photos and a task instruction, the planner produces a multi-trip packing plan. The value of the plan is evaluated by a normalized score based on breakage cost and time cost.}
\label{fig2:benchmark}
\end{figure}

\noindent\textbf{Large Language Model agents.}
LLM agents use language models for reasoning and planning, typically supported by perception, action interfaces, and memory for environmental interaction~\cite{wang2024survey,hong2026learning,song2026model,xi2025rise,yu2026lookstep}. ReAct~\cite{yao2022react} interleaves reasoning, actions, and observations, while Toolformer~\cite{schick2023toolformer} trains language models to invoke APIs. In embodied settings, SayCan~\cite{ahn2022can} incorporates skill feasibility into planning, and Inner Monologue~\cite{huang2022inner} uses environmental feedback to revise plans. Reflexion~\cite{shinn2023reflexion} stores verbal reflections to improve subsequent attempts without parameter updates. Our work focuses on structuring accumulated experience to support reasoning about action consequences.

\noindent\textbf{Agent Memory.}
Agent memory preserves information across interactions to inform future decisions~\cite{xiong2026memory,parashar2026planning,shu2026remem,qiu2026lifemem}. Generative Agents combines experience retrieval with reflection~\cite{park2023generative}, while MemoryBank~\cite{zhong2024memorybank} supports memory updating and selective forgetting. ExpeL~\cite{zhao2024expel} and ReasoningBank~\cite{ouyang2026reasoningbank} distill reusable insights and reasoning strategies from successful and failed experiences. A-MEM~\cite{xu2026mem} organizes memories into interconnected, evolving notes, while AriGraph~\cite{anokhin2024arigraph} integrates semantic and episodic memory within a graph-based world model. In this paper, OntoGAME focuses on connecting stored experience with explicit task conditions and constraints to evaluate candidate plans and anticipate their consequences before execution.

\noindent\textbf{Ontology in Information Science.}
Ontologies explicitly define concepts and relations, providing a shared semantic foundation for knowledge sharing and reuse~\cite{gruber1993translation,ekpo2026verigraph,jiang2026decover,li2026sage}.
Recent work has applied ontologies to LLM agents.
APEX-MEM~\cite{banerjee2026apex} combines an entity-event ontology, append-only storage, and retrieval-time conflict resolution to handle evolving facts.
OaK~\cite{zhang2026toward} uses task feedback to refine automatically constructed ontology schemas and reasoning functions.
Ontologies have also been integrated with hierarchical planning, symbolic verification, and explanatory feedback to support reliable planning and the repair of unsafe plans in complex embodied tasks~\cite{cornelio2025hierarchical,nam2026ontoplan,wu2026grounding}.
Our framework, OntoGAME, uses a shared ontology to connect past experience with current task conditions and assess the consequences of candidate plans. This representation links iterative plan refinement with experience accumulation and reuse across tasks.

\section{PackGAME Benchmark}
\label{sec:benchmark}

\begin{figure*}[tp]
\centering
\includegraphics[width=\linewidth]{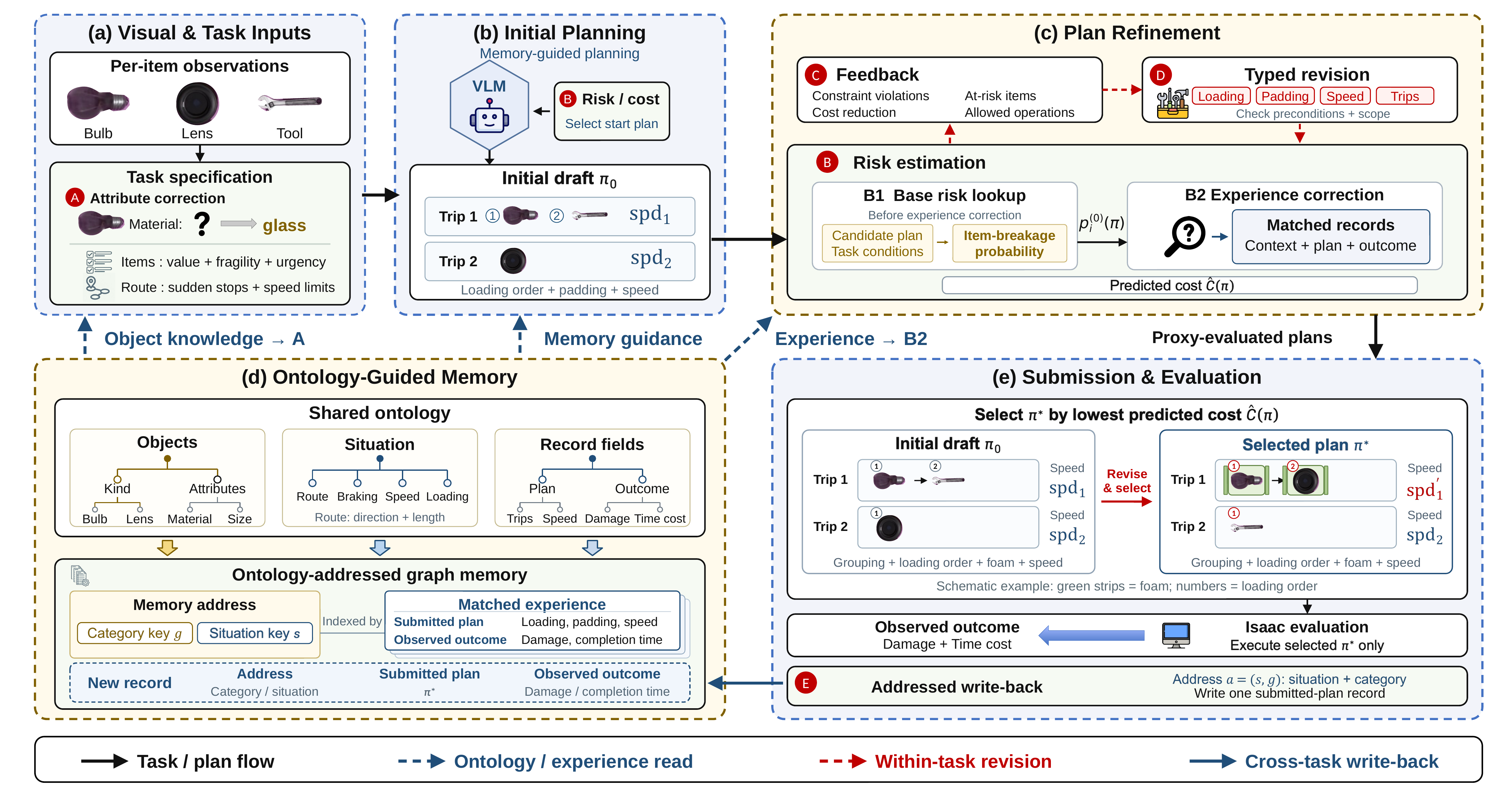}
\caption{Overview of OntoGAME: (a) Visual and task inputs with attribute correction.
(b) Memory-guided initial planning.
(c) Proxy evaluation and structured feedback guide typed plan revision.
(d) A shared ontology indexes object, scene, and plan-outcome records.
(e) Only the selected plan is evaluated in Isaac physics simulator, with its outcome written back for cross-task reuse.}
\label{fig3:method}
\end{figure*}

To evaluate agents on complex visual planning tasks, we introduce \textbf{PackGAME}, a controlled, physics-based benchmark for packing and transport. Given item images and task instructions, agents must interpret visual observations, decide how to group and load items across trips, and minimize execution cost while respecting physical constraints.

\noindent\textbf{Task Design.}
PackGAME is grounded in tote-box packing and delivery in urban logistics. As shown in Figure~\ref{fig2:benchmark},  each order contains dozens of items of varying value and fragility (e.g., lenses, bulbs, beakers, and tools) and is delivered by a single vehicle in one or more trips.
Given an order, a natural-language instruction, and a route condition, the agent specifies the number of trips, the items and loading order for each trip, the foam padding for each fragile item, and the travel speed for each trip.
Extra padding reduces breakage risk at the cost of cargo space, which can require additional trips and increase delivery time.
Each plan is executed in a physics simulator Isaac that models item motion during sudden stops and measures breakage and delivery times.

\noindent\textbf{Dataset Content.}
The dataset comprises 138,240 task instances generated by combining 40 order scenarios, 192 instruction variants, and 18 route conditions. Instructions vary in their notes on item value and fragility, urgency tiers, and speed limits. Routes differ in travel direction, length, and number of sudden stops. Items span approximately eight categories of everyday and precision objects and vary in material, mass, and size. Fragile items require foam padding. The supplementary material details the rules for generating instructions and routes.

\noindent\textbf{Evaluation Metrics.}
We evaluate plans using item breakage and urgency-weighted time cost. Foam padding protects fragile items but reduces container capacity, potentially requiring extra trips and delaying delivery. A good plan therefore has to weigh protection against delivery time according to each item's value and urgency. Formally, a plan $\pi$ has the execution cost
\begin{equation}
  C(\pi) \;=\; \sum_{i \in \mathcal{B}(\pi)} v_i \;+\; \sum_{u \in \mathcal{U}} \lambda_u \, T_u(\pi),
\label{eq:loss}
\end{equation}
where $\mathcal{B}(\pi)$ is the set of broken items, $v_i$ is the value (breakage penalty) of item $i$,
set by its value tier. $\mathcal{U}$ is the set of urgency tiers, $\lambda_u$ is the per-minute cost 
of tier $u$, and $T_u(\pi)$ is the time in minutes until the last item of tier $u$  arrives. Both
$\mathcal{B}(\pi)$ and $T_u(\pi)$ are measured in simulation. We normalize across tasks using the ideal lower bound $C^*$: one trip at maximum allowed speed, without padding or breakage.
A batch of tasks is scored as $BS=\sum_k {C^*_k} / \sum_k  C(\pi_k)$, which we report as a percentage in our experiments.

Beyond the batch score, we report five companion metrics. Mean is the average of per-decision scores $C^*_k/C(\pi_k)$ in percentage, so every decision counts equally rather than in proportion to its execution cost. Breakage and Time cost are the two components of the execution cost in Eq.~(1), each summed over all decisions. Worst-5\% is the mean execution cost of the worst 5\% of decisions (tail risk), without normalization by $C^*$. Calls is the average number of 217 planning-model calls per decision. Score and Mean are higher-is-better; the others are lower-is-better. Tables~2--4 also report Total cost, $\sum_k C(\pi_k)$, and Max, $\max_k C(\pi_k)$. %

\section{Ontology-Guided Agent Memory}
\label{sec:method}
The proposed OntoGAME organizes execution experience under a shared ontology to support visual task planning. In this section, we first introduce the ontology-guided memory representation that organizes execution experience under a shared semantic structure. We then describe how this memory supports initial planning and proxy-based evaluation with structured feedback for typed plan revision. Finally, we explain how execution outcomes are written back to memory for reuse across tasks.

\subsection{Ontology-Guided Memory Representation}
\label{sec4.1}
The ontology in our framework is formalized as:
\begin{equation}
    \mathcal{O} = (\mathcal{C}, \mathcal{H}_{\mathcal{C}}, \mathcal{M}, \delta, \mathcal{S}, \mathcal{K}, \Pi),
\end{equation}
where $\mathcal{C}$ denotes the set of object categories, and $\mathcal{H}_{\mathcal{C}}$ defines the subsumption hierarchy over categories (the \emph{object tree}); $\mathcal{M}$ denotes the set of physical attributes (e.g., material, fragility), with $\delta: \mathcal{C} \to \mathcal{M}$ mapping each category to its default attribute values; $\mathcal{S}$ denotes the set of situations organized into a \emph{situation tree} along operational factors such as route, hard braking, vehicle speed, and loading state; $\mathcal{K}$ represents the packing constraints (e.g., capacity limits); and $\Pi$ specifies the allowed operation set for plan revision (relocating items, modifying cushioning, adjusting speed, splitting trips, and merging trips), where each operation $o \in \Pi$ carries a precondition and an affected scope that are verified prior to execution so that the operation acts strictly upon affected items. Together, the category and situation hierarchies form the addressing scheme for memory: each experience is indexed by an address $a = (s, g)$, where $s \in \mathcal{S}$ denotes a situation cell and $g \in \mathcal{C}$ denotes an object category. Historical executions are recorded entry by entry into the \emph{experience net} (a graph memory) $\mathcal{D}_{\mathrm{mem}} = \{(a_t, x_t, y_t)\}$, where $x_t$ is the submitted plan and $y_t$ is its physical execution outcome. Write-back occurs post-execution (Section~\ref{sec4.4}), whereas retrieval performs address-based lookup, borrowing experience upward along the situation tree from the nearest populated cell whenever the target address lacks direct records. Consequently, the memory in our framework is not an unstructured log, but an ontology-indexed graph directly queryable for planning.

\subsection{Memory-Guided Initial Planning}
\label{sec4.2}
As shown in Figure~\ref{fig3:method}, given per-item images and task instructions, the VLM first parses the visual inputs into a task manifest (specifying the category and quantity of each item) and performs visual attribute correction via the default mapping $\delta$: whenever the image reading conflicts with a category default, the ontology default takes precedence. Next, the system performs experience retrieval and risk estimation: historical records matching the current situation and categories are retrieved from $\mathcal{D}_{\mathrm{mem}}$ (excluding records from the current order). Risk estimation is anchored by a base breakage-chance table and progressively bias-corrected at each address using historical outcomes to form a proxy, which predicts the breakage probability $p_i(\pi)$ of each item under a candidate plan $\pi$ and estimates its total cost as:
\[
\widehat{C}(\pi)
=
\sum_i p_i(\pi)v_i
+
\sum_{u \in \mathcal{U}} \lambda_u \widehat{T}_u(\pi),
\]
where $v_i$ and $\lambda_u$ follow the definition in Eq.~\eqref{eq:loss}, and $\widehat{T}_u(\pi)$ is the estimated time in minutes. The program selects the start plan with the lowest predicted cost from retrieved experiences and includes it in the prompt alongside the task manifest and corrected attributes, guiding the VLM to produce its first draft plan. Each plan is represented as a trip-by-trip loading manifest specifying item grouping, cushioning configuration, and loading/unloading sequence. Please see the supplementary material for the full schema. Soft items that can neither break nor damage other items (e.g., gloves and towels) are ignored by the initial packing layout; after loading, they are simply placed on top of the load of their assigned trip.

\subsection{Feedback-Driven Plan Revision}
\label{sec4.3}
For each candidate plan, the same proxy estimates per-item breakage chances $p_i(\pi)$ and the predicted total cost $\widehat{C}(\pi)$; simulation is carried out entirely over the proxy, while the access to the golden physics simulator is only available for the final submitted plan.The simulation outputs are translated into \emph{structured feedback} comprising four fixed components: violated constraints (e.g., capacity violations), items at risk of breakage, the estimated cost reduction achievable by revision, and the menu of candidate operations from $\Pi$; grounded in the shared vocabulary of ontology attribute defaults and the plan representation, this feedback keeps revision within a structured action space. 
The VLM selects typed operations from the menu; the program verifies their preconditions and applies them within their specified scopes to address constraint violations and protect fragile or high-value items. The loop runs for at most three rounds, with proxy-based reevaluation after each revision. The program submits the candidate with the lowest proxy-estimated cost among the start plan and revised drafts. Stopping criteria and the complete operation table are provided in Appendix.

\subsection{Cross-Task Memory Update}
\label{sec4.4}

After physical execution using Isaac, the submitted plan $\pi$ and its observed outcome are written back to the experience net as a single record indexed by the ontology-defined address $a=(s,g)$; intermediate drafts are omitted. Subsequent tasks retrieve records at matching addresses, using hierarchical fallback when direct records are unavailable. During evaluation, all records from the current order are excluded from memory retrieval and proxy calibration (held out by order). Details of write-back deduplication, conflict resolution, and volume are provided in Appendix.

\section{Experiments}
\label{sec:experiments}

\begin{table*}[t]
\centering\small
\caption{Planning performance on the PackGAME planning test set.}
\label{tab:main}
\begin{tabular*}{\textwidth}{@{\extracolsep{\fill}}lrrrrrr@{}}
\toprule
Method & Score $\uparrow$ & Mean $\uparrow$ & Breakage $\downarrow$ & Time cost $\downarrow$ & Worst-5\% $\downarrow$ \\
\midrule
Greedy fill-and-go & 27.86 & 33.05 & 240 & 1859.4 & 53.27 \\
One item per trip & 2.85 & 3.33 & 303 & 20199.7 & 649.16 \\
kNN case-based memory & 24.10 & 43.18 & 1328 & 1098.9 & 65.03 \\
Random-forest policy & 43.59 & 49.27 & 255 & 1086.7 & 41.96 \\
Logistic-regression policy & 40.27 & 50.43 & 380 & 1072.2 & 52.31 \\
One-shot agent & 45.22 & 51.28 & 180 & 1113.3 & 44.78 \\
Self-Refine & 48.17 & 51.47 & 102 & 1112.1 & 37.61 \\
\midrule
\textbf{OntoGAME} & \textbf{53.66} & \textbf{56.58} & \textbf{74} & \textbf{1015.8} & \textbf{36.84} \\
\bottomrule
\end{tabular*}
\end{table*}

\begin{table*}[t]
\centering\small
\caption{Ablation of plan initialization, ontology-based prompt phrasing, iterative refinement, and memory write-back.}
\label{tab:ablation}
\begin{tabular*}{\textwidth}{@{\extracolsep{\fill}}lrrrrrr@{}}
\toprule
Variant & Score $\uparrow$ & Mean $\uparrow$ & Time cost $\downarrow$ & Total cost $\downarrow$ & Max \\
\midrule
\textbf{OntoGAME (full)} & \textbf{53.66} & \textbf{56.58} & \textbf{1015.8} & \textbf{1089.8} & \textbf{49.92} \\
\midrule
w/o iterative refinement (draft only) & 51.39 & 52.69 & 1105.9 & 1137.9 & \textbf{49.92} \\
w/o ontology-phrased prompt (draft only) & 49.95 & 50.99 & 1131.9 & 1170.9 & 50.92 \\
w/o VLM (memory start plan only) & 51.84 & 55.24 & 1039.2 & 1128.2 & 55.47 \\
w/o write-back  & 53.66 & 56.57 & 1015.9 & 1089.9 & 49.92 \\
\bottomrule
\end{tabular*}
\end{table*}

\subsection{Experimental Settings} 
\noindent\textbf{Baselines.}
We compare OntoGAME with seven baselines: two rule-based strategies (Greedy fill-and-go and One item per trip), a kNN case-based memory, random-forest and logistic-regression policies, a memory-free one-shot agent, and Self-Refine, which iteratively revises its plans. OntoGAME and Self-Refine use the same planner, Claude Opus 5.5. All methods are evaluated on the same test set using a common Isaac simulation and scoring protocol. For each test order, we exclude its records from memory retrieval and proxy calibration.

\noindent\textbf{Experience records and test set.}
The PackGAME planning test set comprises 200 decisions from 36 orders, stratified by item count. For each test order, we build the memory and calibrate the cost proxy using only the records from other orders in the pool of 3,680 historical records.

\begin{figure}[t]
\centering
\includegraphics[width=\columnwidth]{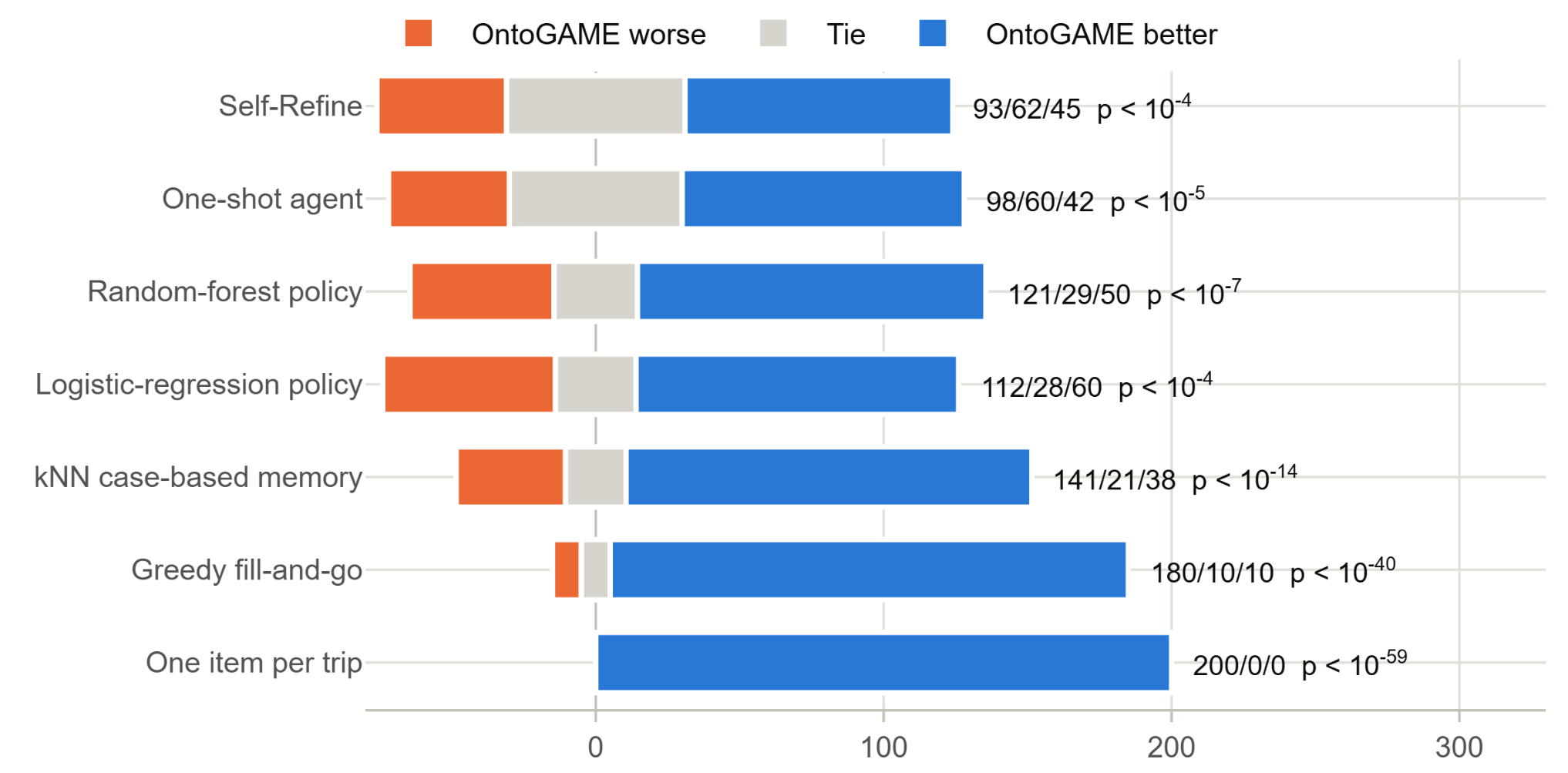}
\caption{Paired outcomes across 200 decisions. Bars show OntoGAME’s wins (blue), ties (grey), and losses (orange) against each baseline based on execution cost. Labels report win/tie/loss counts and two-sided sign-test \(p\)-values excluding ties.}
\label{fig4:exp}
\end{figure}

\subsection{Quantitative Results} 

OntoGAME leads all seven baselines on the five planning metrics across 200 PackGAME decisions in Table~\ref{tab:main}. With the same planning model as Self-Refine, the strongest baseline, OntoGAME raises the normalized batch score from 48.17\% to 53.66\%, a gain of 5.49 percentage points. The mean per-decision score also rises from 51.47\% to 56.58\%, showing that the gain holds when decisions are weighted equally. OntoGAME also leads the random-forest policy, the best non-LLM baseline by batch score, by 10.07 percentage points.
Compared with Self-Refine, OntoGAME reduces the aggregate breakage penalty by 27.5\% and the urgency-weighted delivery cost by 8.7\%. It achieves the lowest mean execution cost on the worst 5\% of decisions (36.84). More detailed analysis is presented in Section~\ref{sec:analysis}.

\begin{figure}[t]
\centering
\includegraphics[width=\columnwidth]{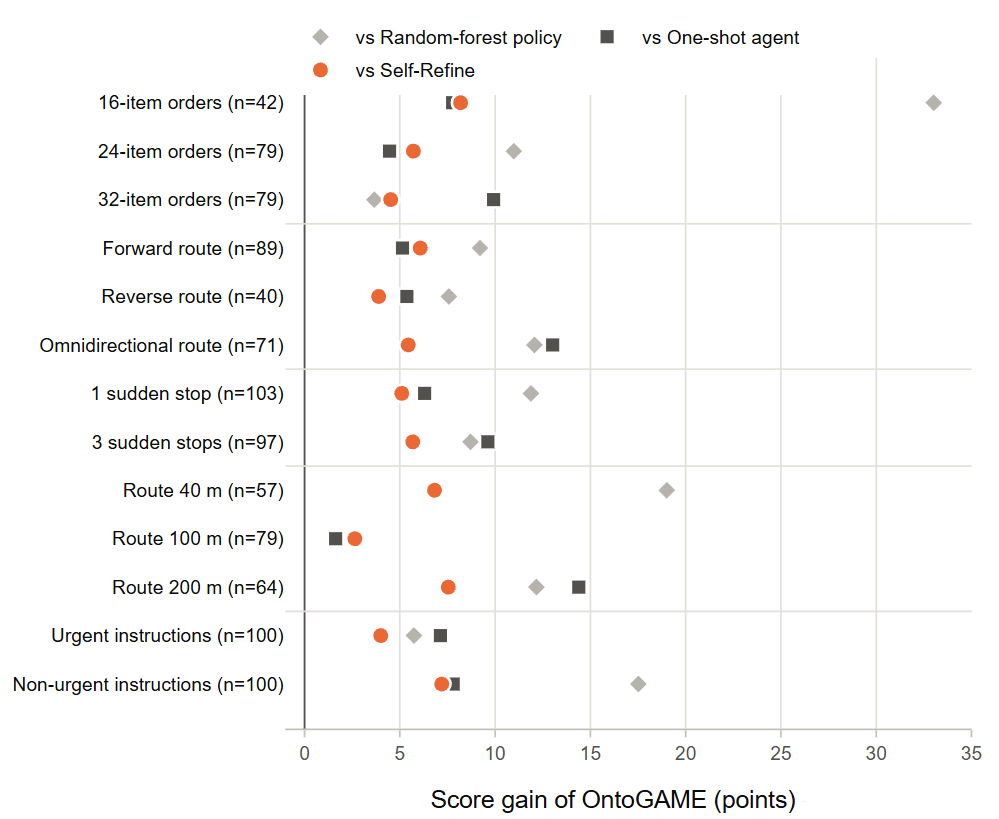}
\caption{Consistent gains across task strata. OntoGAME outperforms all three baselines in all 13 strata (39/39 positive comparisons). Gains are score differences in points (OntoGAME minus baseline); \(n\) denotes decisions per stratum.}
\label{fig5:exp}
\end{figure}

\begin{figure}[t]
\centering
\includegraphics[width=\columnwidth]{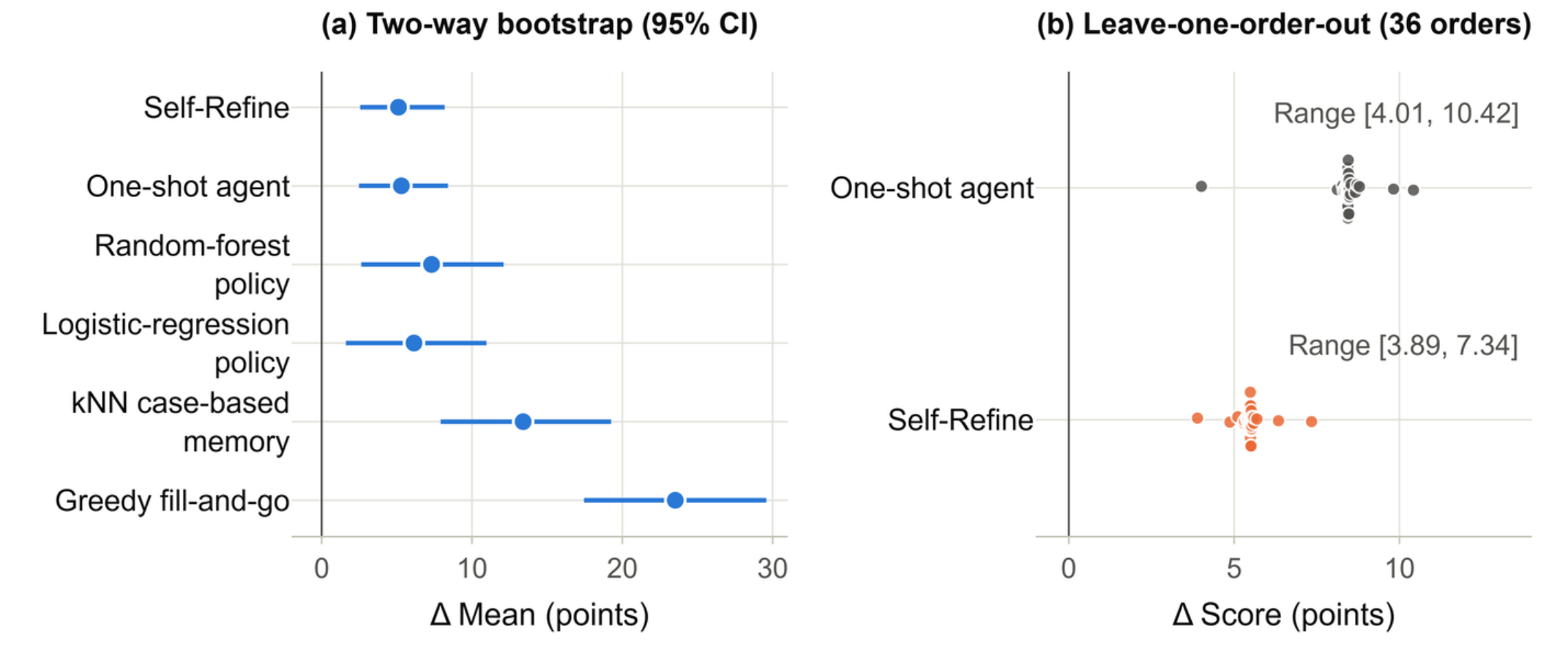}
\caption{Statistical robustness, where $\Delta$ denotes OntoGAME minus baseline: (a) all 95\% two-way bootstrap CIs for $\Delta$ Mean lie above zero, and (b) $\Delta$ Score remains positive against both LLM baselines across all 36 leave-one-order-out evaluations.}
\label{fig6:exp}
\end{figure}

\begin{figure}
\centering
\includegraphics[width=\columnwidth]{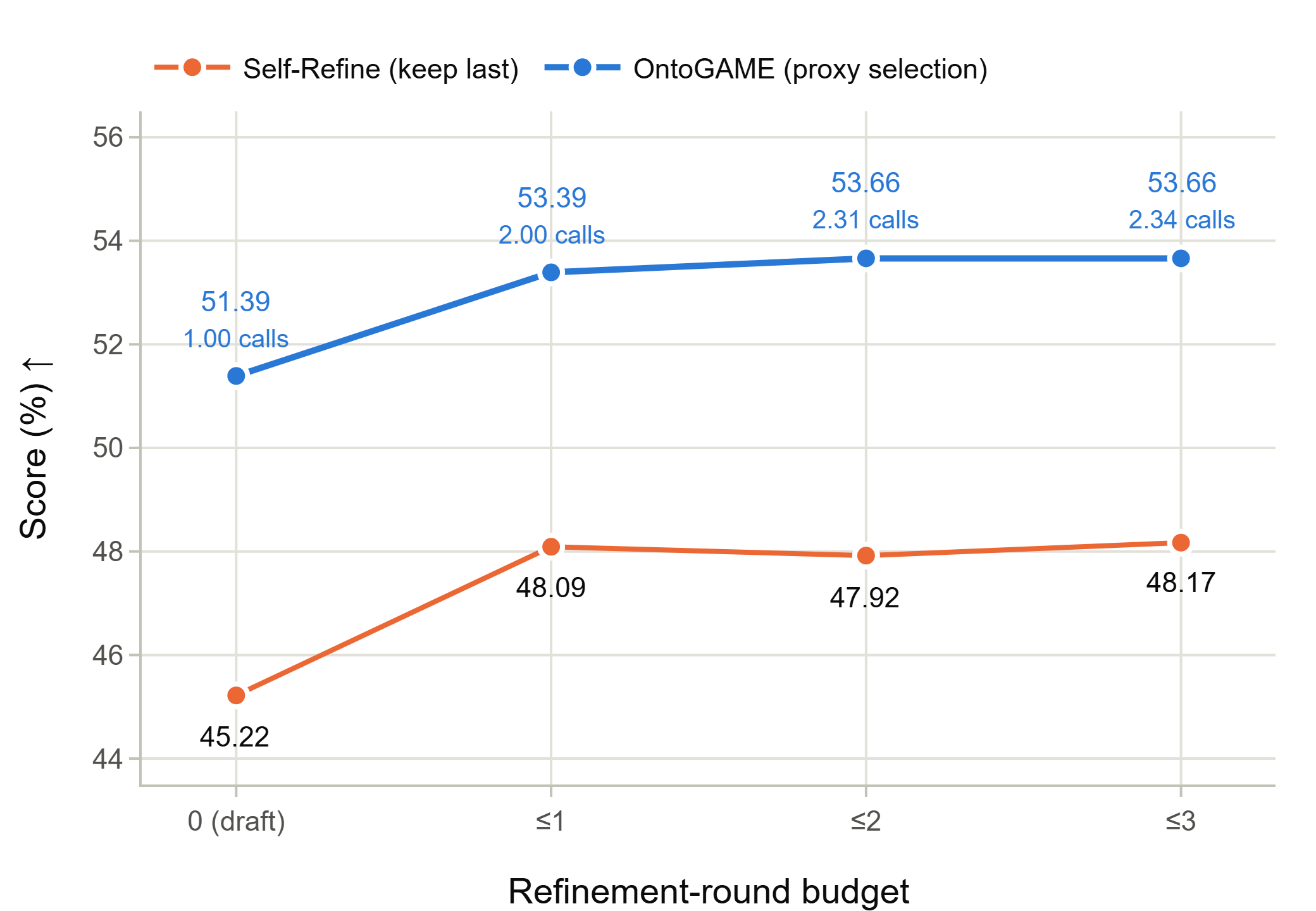}
\caption{The convergence of refinement gains for the proposed OntoGAME and the Self-Refine baseline.}
\label{fig7:exp}
\end{figure}

\begin{table*}[t]
\centering\small
\caption{Effects of typed plan operations on iterative refinement and one-shot plan repair.}
\label{tab:repair}
\begin{tabular*}{\textwidth}{@{\extracolsep{\fill}}lrrrrrr@{}}
\toprule
Variant & Score $\uparrow$ & Mean $\uparrow$ & Time cost $\downarrow$ & Total cost  $\downarrow$ & Max \\
\midrule
\textbf{OntoGAME (full)} & \textbf{53.66} & \textbf{56.58} & \textbf{1015.8} & \textbf{1089.8} & \textbf{49.92} \\
\midrule
\quad w/o piece moves & 50.87 & 55.15 & 1076.6 & 1149.6 & 50.58 \\
\quad w/o speed changes & 53.32 & 56.11 & 1019.9 & 1096.9 & \textbf{49.92} \\
\quad w/o trip restructuring & 53.60 & 56.44 & 1017.1 & 1091.1 & \textbf{49.92} \\
\midrule
One-shot + repair (all operations) & 49.66 & 55.65 & 1051.7 & 1177.7 & 107.81 \\
One-shot only & 45.22 & 51.28 & 1113.3 & 1293.3 & 127.58 \\
\bottomrule
\end{tabular*}
\end{table*}

\begin{table*}[t]
\centering\small
\caption{Effect of visual attribute correction on planning performance with Qwen-VL models.}
\label{tab:correction}
\begin{tabular*}{\textwidth}{@{\extracolsep{\fill}}lrrrrrr@{}}
\toprule
Perception & Score $\uparrow$ & Mean $\uparrow$ & Time cost $\downarrow$ & Total cost $\downarrow$ & Max \\
\midrule
\textbf{OntoGAME (full)} & \textbf{53.66} & \textbf{56.58} & 1015.8 & \textbf{1089.8} & \textbf{49.92} \\
\midrule
Qwen-VL-8B + visual correction & 43.71 & 49.90 & 1016.0 & 1338.0 & 50.92 \\
Qwen-VL-8B w/o visual correction & 30.15 & 47.14 & \textbf{995.0} & 1940.0 & 127.58 \\
\midrule
Qwen-VL-32B + visual correction & 46.01 & 51.16 & 1025.2 & 1271.2 & 50.92 \\
Qwen-VL-32B w/o visual correction & 37.98 & 49.25 & 1016.8 & 1539.8 & 89.25 \\
\bottomrule
\end{tabular*}
\end{table*}

\subsection{Qualitative Results}
\begin{figure*}[t]
\centering
\includegraphics[width=\linewidth]{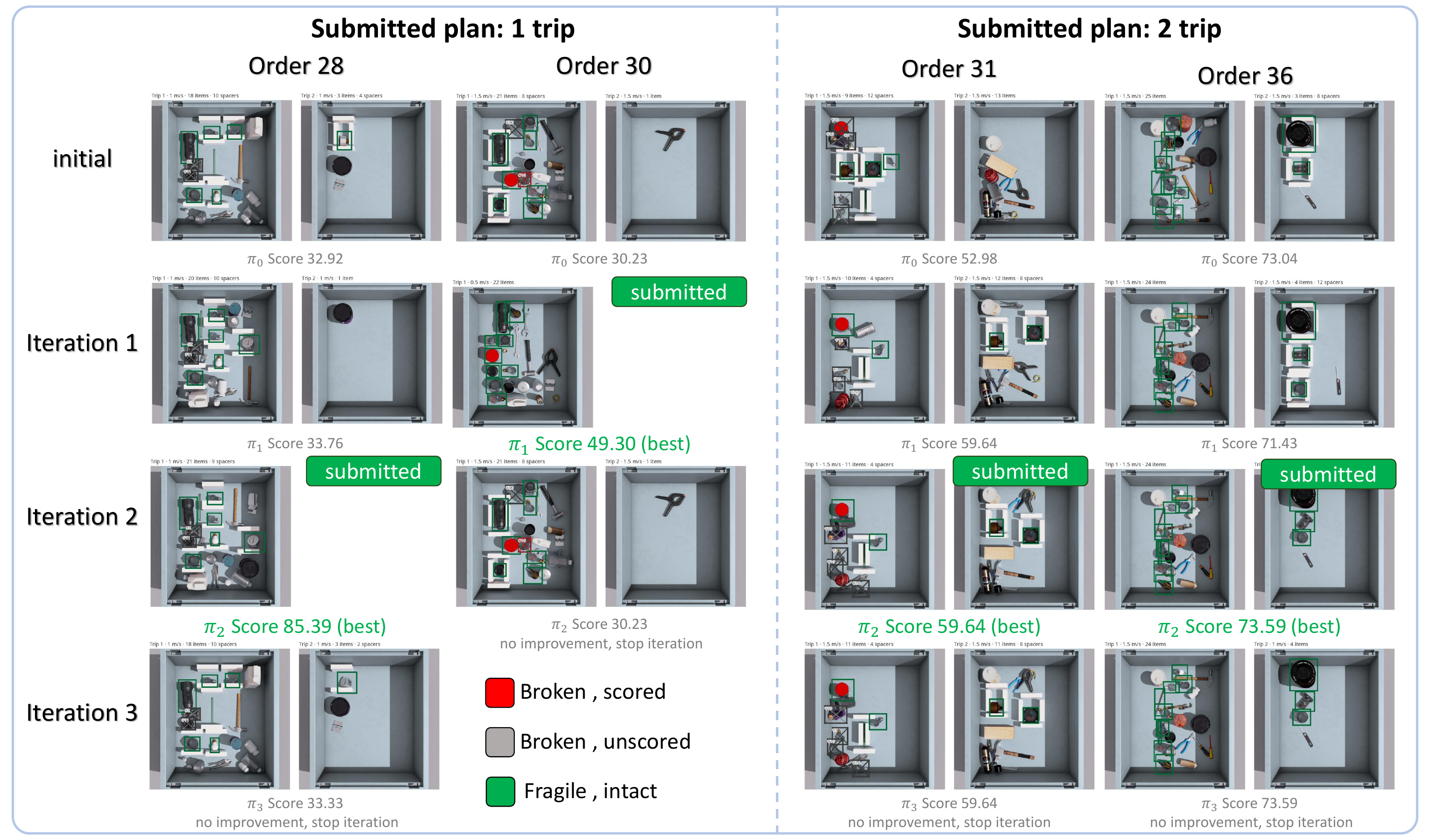}
\caption{Qualitative results of how OntoGAME obtains the final plan. Each column traces an order from the initial plan $\pi_0$ through successive revisions, with execution scores shown below; green labels mark the submitted plans, which may precede the final revision. Trip subtitles report items placed on the bin floor; soft items stacked on top are carried but excluded from the physics and render. All candidate plans, including non-submitted ones, were additionally executed in Isaac outside the planning loop for reporting; the loop itself revises and selects plans using only the cost proxy (Section 4.3).}
\label{fig9:qualitative}
\end{figure*}

Figure~\ref{fig9:qualitative} illustrates OntoGAME's refinement and selection process across four orders. For orders 28 and 30, the selected one-trip plans improve the scores from 32.92 to 85.39 and from 30.23 to 49.30, respectively. For orders 31 and 36, the selected plans retain two trips while improving the scores from 52.98 to 59.64 and from 73.04 to 73.59.

These trajectories also highlight the importance of plan selection. In order 28, the third revision reduces the score from 85.39 to 33.33; in order 30, the second revision reverses the first-round improvement. OntoGAME submits the earlier plans $\pi_2$ and $\pi_1$, respectively, preserving their gains. These cases illustrate how refinement and candidate selection work together when successive revisions degrade or plateau.

\subsection{Ablation Study}

In Table~\ref{tab:ablation}, the memory-selected start plan scores 51.84\% with zero model calls, slightly above the model-generated draft (51.39\%). Ontology-based prompt phrasing adds 1.44 percentage points in the draft-only setting, and iterative refinement adds 2.27 points, bringing the score to 53.66\%. The batch score rounds to 53.66\% with or without memory write-back.

In Table~\ref{tab:repair}, disabling piece moves causes the largest drop in batch score, from 53.66\% to 50.87\%, driven by higher urgency-weighted delivery costs. Disabling speed changes and trip restructuring reduces the score by 0.34 and 0.06 percentage points, respectively. Typed repair also raises the one-shot agent's batch score from 45.22\% to 49.66\% at one model call per decision.

On the planning test set, visual attribute correction improves the batch scores of Qwen-VL-8B and Qwen-VL-32B by 13.56 and 8.03 percentage points, respectively in Table~\ref{tab:correction}. Their breakage penalties fall by 65.9\% and 53.0\%, respectively. The maximum per-decision cost drops to 50.92 for both models, close to the full OntoGAME system's 49.92.

\subsection{Analysis}
\label{sec:analysis}
In this part, we address several key questions and highlight interesting findings from our analysis.

\noindent\textbf{Q1: How do memory and ontology-based prompting support plan initialization?}
\textbf{A1:} Memory-selected start plans achieve a batch score of 51.84\% without model calls, slightly above the model-generated drafts (51.39\%). In the draft-only comparison, ontology-based prompt phrasing improves the score from 49.95\% to 51.39\% in Table~\ref{tab:ablation}.

\noindent\textbf{Q2: Do iterative refinement and plan selection improve performance?}
\textbf{A2:} The full refinement loop improves the batch score from 51.39\% to 53.66\% over draft-only planning, a gain of 2.27 percentage points in Table~\ref{tab:ablation}. For Order~28, cost-based selection retains an earlier candidate that scores 85.39\% in simulation, compared with 33.33\% for the final revision in Figure~\ref{fig9:qualitative}.

\noindent\textbf{Q3: Do the aggregate gains hold at the decision level?}
\textbf{A3:} In paired comparisons of execution cost, OntoGAME wins more decisions than it loses against every baseline in Figure~\ref{fig4:exp}. Excluding ties, it wins 93 of 138 decisions against Self-Refine (67.4\%, \(p=5.4\times10^{-5}\)) and 98 of 140 against the one-shot agent (70.0\%, \(p=2.5\times10^{-6}\)), with \(p\)-values from two-sided sign tests.

\noindent\textbf{Q4: Are OntoGAME's gains consistent across task conditions?}
\textbf{A4:} OntoGAME achieves a higher batch score in all 39 comparisons with three baselines across 13 strata spanning order size, route geometry, sudden stops, route length, and urgency in Figure~\ref{fig5:exp}. Its gains over the one-shot agent reach 14.39 percentage points on 200\,m routes and 13.02 points on omnidirectional routes.

\noindent\textbf{Q5: How robust are the performance gains?}
\textbf{A5:} All 95\% confidence intervals from the two-way bootstrap for gains in mean per-decision score lie entirely above zero in Figure~\ref{fig6:exp}. OntoGAME also retains its batch-score advantage over both LLM baselines when each of the 36 orders is excluded in turn.

\noindent\textbf{Q6: How many refinement rounds are needed?}
\textbf{A6:} One round raises OntoGAME's batch score from 51.39\% to 53.39\%, capturing 88\% of the total refinement gain. Two rounds suffice to reach the best observed score of 53.66\% in Figure~\ref{fig7:exp}.

\noindent\textbf{Q7: Can visual attribute correction substitute for a larger perception model?}
\textbf{A7:}On the planning test set, Qwen-VL-8B with correction scores 43.71, surpassing the uncorrected Qwen-VL-32B (37.98) by 5.73 points in Table 4; targeted correction thus compensates for model scale, reducing reliance on larger perception models in compute-constrained industrial edge deployments. We also note that the two corrected variants share the same maximum cost (50.92), \textit{i.e.}, the worst case falls on the same hard test sample. Meanwhile, the uncorrected variants have much larger Max cost (127.58 and 89.25), which means that they perform worse on extreme cases without visual correction.

\section{Conclusion}
\label{sec:conclusion}
In this paper, we introduced \textbf{OntoGAME}, an ontology-guided memory framework for visual task planning. Its central design is a shared ontology that both corrects visually inferred object attributes and retrieves prior plans and outcomes under comparable task conditions. The retrieved outcomes calibrate breakage estimates for constraint-checked plan refinement and selection, and each executed plan adds a new record for future tasks. We also constructed \textbf{PackGAME}, a physics-based benchmark with 138,240 configurations that test the trade-off between breakage risk and urgency-weighted delivery time under cargo capacity constraints. 
On the planning test set, OntoGAME outperforms all seven baselines. More broadly, an explicit ontology lets agents represent the conditions under which past execution outcomes can inform new decisions. Future work can investigate how agents extend these ontologies as they encounter new objects and constraints, and how well the resulting memories transfer across physical task domains.

\section*{LLM Usage Statement}
In this paper, Large Language Models were used as foundational components of the agents evaluated in this work, with the specific models and their roles described in the experimental section. During manuscript preparation, we used GPT-6 for language polishing and suggestions for improving the manuscript. The authors wrote the initial draft, critically assessed the suggestions, and personally revised and finalized the manuscript. The authors take full responsibility for the content, accuracy, originality, and integrity of this work.

{
    \small
    \bibliographystyle{ieeenat_fullname}
    \bibliography{main}
}

\clearpage
\appendix
\section*{Supplementary Material}
\setcounter{figure}{0}
\setcounter{table}{0}
\renewcommand{\thefigure}{S\arabic{figure}}
\renewcommand{\thetable}{S\arabic{table}}

\section{Benchmark Construction}
\label{supp:bench}

\subsection{Item Categories, Attributes, and Tiers}
\label{supp:items}

Each order contains physical items drawn from a library of everyday and precision objects, organized into roughly eight coarse categories: lenses, bulbs, beakers, thermometers, gauges, jars and metal cans, tools, and soft goods (Figure S1). The agent cannot see the item list directly; it receives one photograph per item and must infer the item's category and material from the image. The VLM outputs one of 26 fine-grained kind names (beaker, block, bolt, bottle, bulb, can, clamp, drill, flashlight, gauge, glove, hammer, hinge, jar, lens, nut, padlock, pliers, rag, scissors, screwdriver, sponge, spray, tape, thermometer, wrench) or ``other''.
The rendered assets carry finer instance names, which the readings fold into this vocabulary or into other: a lightbulb is read as a bulb, a towel as a rag, a jug as a bottle, and a canister as a can.
Materials take three values that matter for planning: brittle (glass-like items that can break, e.g., beakers, bulbs, lenses, thermometers), hard (rigid items that cannot break but can crush what they rest on, e.g., hammers, wrenches, cans, drills), and soft (deformable items that neither break nor endanger other items, e.g., gloves, rags, sponges, and tape). Item values follow five tiers of 40, 15, 5, 1, and 0 points: a broken item incurs its value as a breakage penalty, and a zero-tier item is expendable. Delivery urgency is set per item by five tiers whose per-minute costs $\lambda$ are 0.05, 0.2, 0.5, 1.0, and 5.0 points.

\begin{figure*}[t]
\centering
\begin{minipage}{0.8\textwidth}
\includegraphics[width=\linewidth]{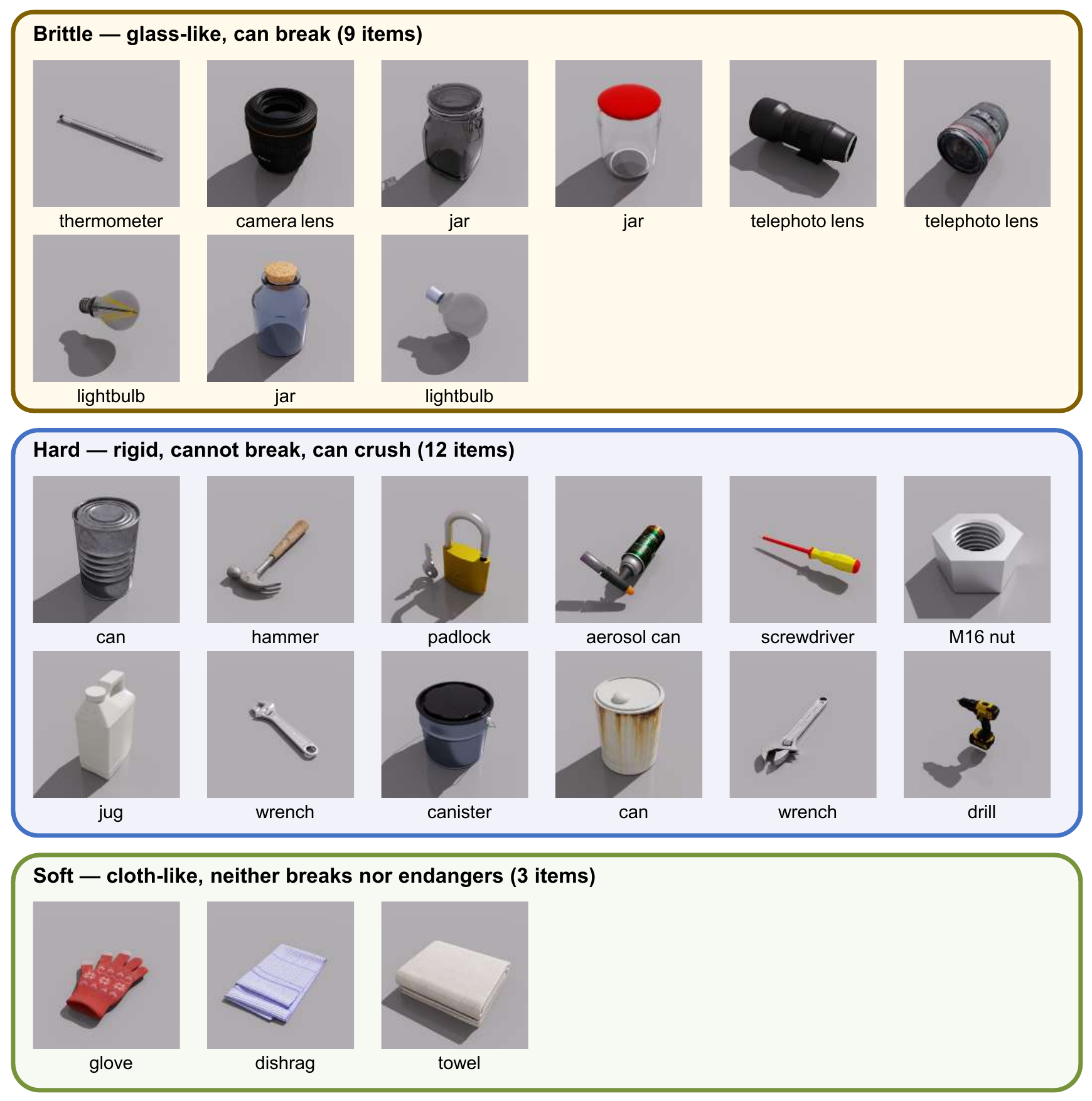}
\caption{The 24 items of the example order of Figure 2 of the main paper,
grouped by material class; labels give the item kind. Three jars are brittle
but carry zero value in this order, so their breakage is not penalized.}
\label{fig:sgallery}
\end{minipage}
\end{figure*}

The mapping from category to default material is fixed by a concept table obtained blind: a large language model, given none of the photographs, the item library, or any outcome, was asked for each kind name whether the kind itself determines fragility. The table was elicited in three independent passes under majority vote, with ties recorded as ``varies by item'', and frozen before any planning code used it. In the frozen table, four kinds are brittle (beaker, bulb, lens, thermometer), three vary by item (bottle, gauge, jar), four are soft (glove, rag, sponge, tape), and the remaining fifteen are hard. This frozen table supplies the default map $\delta$ of Section~4.1 of the main paper. Two aspects of the precedence rule of Section~4.2 are made explicit here: a kind whose material varies by item keeps the image reading, and the category itself is never corrected, so a misread category is looked up as given, which is part of the realistic setting.

\subsection{Instruction Variants}
\label{supp:instructions}

Each order scenario is paired with 192 natural-language instruction variants, generated as 12 value-tier assignments crossed with 16 urgency and speed-limit phrasings. A value-tier assignment gives each fragile category in the order one of the five value tiers, lists the kinds that the instruction explicitly protects from knocks, and leaves the remaining categories at a default tier. The 16 phrasings render the delivery urgency in natural language and, in some of them, impose a speed limit: across the 192 variants, 144 carry no speed limit, 12 limit trips to 0.5 m/s, and 36 limit trips to 1.0 m/s. These variants form the instruction axis of the 138,240 task instances introduced in Section 3.

\subsection{Route Conditions}
\label{supp:routes}

Routes vary along three factors: travel direction, the number of sudden stops, and route length. The direction factor fixes the maneuvers of a trip and, with them, the directions from which sudden stops jolt the load. On forward routes the vehicle drives straight, and every sudden stop jolts the load toward the front of the tote; on reverse routes the vehicle reverses out of and back into the loading bay, so the jolts alternate between the front and the rear; on omnidirectional routes the vehicle enters and exits the loading bay sideways, so the jolts include both side faces in addition to the front. Routes carry one or three sudden stops, and their lengths are 40, 100, or 200 m, which at the maximum vehicle speed adds roughly 27 to 133 s of driving per trip on top of the fixed 60 s loading time. Crossing the three factors yields the 18 route conditions, and every order scenario and instruction variant is paired with all 18, so route effects are always measured on identical orders and instructions. The direction factor also changes which faces of the tote are at risk, and hence which padding placements protect the load: the front face on forward routes, the front and rear faces on reverse routes, and the side faces as well on omnidirectional routes.

\subsection{Execution and Cost}
\label{supp:execution}

Plans are executed in Isaac (Section~3 of the main paper). Three execution details are given here. First, trips run sequentially with a single vehicle, and the travel speed of each trip is chosen from 0.5, 1.0, and 1.5~m/s (the vehicle maximum), additionally capped by the instruction's speed limit when one is given. Second, the duration of a trip is a fixed 60~s loading and unloading time, plus 5~s per padding block placed, plus the travel time (route length over speed), plus 3~s per sudden stop; from the second trip onward the empty return trip is included. Third, the ideal lower bound $C^{*}$ of Eq.~(1) of
the main paper is an unreachable floor for every decision.

\section{Evaluation Protocol}
\label{supp:protocol}

\subsection{Development and Test Sets}
\label{supp:sets}

All design choices and development iterations used a fixed development split of 400 decisions, ten from each of the 40 order scenarios, drawn up before development began and covering all route directions, sudden-stop counts, and route lengths; this split never enters the reported results. The test set of Section~5.1 of the main paper holds 200 decisions from 36 orders; by order size, 42 fall on 16-item orders, 79 on 24-item orders, and 79 on 32-item orders. The sampled decision sequence was frozen (checksum recorded) before any final evaluation ran.

\subsection{Preregistration and Statistical Criteria}
\label{supp:prereg}

Every experiment followed a preregistration discipline: the sample, arms, metrics, and judgment criteria were written down and frozen with a recorded checksum before the run started; after the run, no arms were added and no metrics were switched, and a null result is reported as such. Table~\ref{tab:s1frozen} lists the frozen artifacts of the experiments referenced in this supplementary. For paired differences in mean per-decision score we report 95\% bootstrap confidence intervals, and a gain is called reliable only when the interval lies entirely above zero; win/tie/loss counts against a baseline are tested with two-sided sign tests excluding ties.

\begin{table}[t]
\centering
\small
\caption{Frozen artifacts of the decision sets and preregistered experiments
underlying this supplementary (md5 prefixes).}
\label{tab:s1frozen}
\begin{tabular}{@{}p{0.70\columnwidth}r@{}}
\hline
Artifact & md5 prefix \\
\hline
Test-set sample (200 decisions, frozen order) & c9af4b0b \\
Development split (400 decisions, fixed) & 3765fd47 \\
Concept table for attribute correction & f2279553 \\
Reading arms of the visual-correction experiment (Table 4) & 3997fa5f \\
Full-system run configuration & 67c13039 \\
Typed-repair rules & 973ce011 \\
Write-back ladder & 3a920d4c \\
\hline
\end{tabular}
\end{table}

\section{Plan Representation and Refinement}
\label{supp:plan}

Section~4.3 of the main paper describes the refinement loop and defers three details to this supplementary: the full plan schema, the stopping criteria, and the operation table. This section supplies all three at reimplementation depth, following the life of a candidate plan: what a plan is, how the program checks it and prices its defects, what the planner may change on it, and when the loop stops.

\subsection{Plan Schema}
\label{supp:schema}

The full schema behind the trip-by-trip loading manifest of Section~4.2 of the main paper is as follows. Each trip stores the items assigned to it in loading order, its travel speed, and, for each fragile item on that trip, a foam-padding placement (none, one block in front, one block in front and one behind, or one block on each of the four sides). Floor positions are computed and verified by the packing routine, so every submitted plan is physically feasible: each item appears in exactly one trip, each floor packing fits in the tote, and speeds respect the limit. Soft items hold no floor positions; they ride on top of their trip's load (Section~4.2 of the main paper) and are excluded from the physics and the render, so subtitles of the graphs count only items standing on the bin floor (as in Figure~8 of the main paper): a trip carrying 20 items of which 3 are soft reports 17 items.

\subsection{Constraint Checks and Structured Feedback}
\label{supp:checks}

For each candidate plan the program checks a fixed list of constraints: every item appears in exactly one trip; every trip's speed respects the limit; every trip's floor packing fits; soft items hold no floor positions; padding is placed only on fragile items whose breakage carries a positive penalty; and no urgency tier is delayed by a trailing trip that carries only one or two of its items. The first four checks keep a candidate physically executable; the last two flag padding and grouping choices that only waste cost. Each detected violation is translated, with the proxy, into an estimated recoverable cost: for example, the urgency-weighted delay caused by an overloaded trip, or the change in predicted breakage from adding or removing one item's padding. These per-violation estimates, together with the constraint labels and the at-risk items, populate the four feedback components of Section~4.3 of the main paper; the operation menu is described next.

\subsection{Typed Operations}
\label{supp:ops}

The complete menu referenced in Section~4.1 and Section~4.3 of the main paper contains five typed operations, listed in Table~\ref{tab:s2ops}. A candidate operation is adopted only if the proxy's estimated total cost drops by at least 0.01 points and rechecking all constraints introduces no new violation; among accepted candidates, the one with the lowest estimated cost is applied. Each revision applies at most three operations.

\subsection{Stopping Rule and Plan Selection}
\label{supp:stopping}

Section~4.3 of the main paper caps the refinement loop at three rounds and selects by the lowest proxy-estimated cost; the rule promised there is an early stop: after each round the proxy re-estimates every candidate, and the loop stops as soon as the round's revisions fail to estimate below the best estimate seen so far. Because the best-so-far minimum is tracked across rounds, a draft from an early round remains eligible for submission, which is why the submitted plans in Figure~8 of the main paper sometimes precede the final revision;  all eight traces are reproduced in Figure S2.

\begin{figure*}[t]
  \centering
  \includegraphics[width=\textwidth]{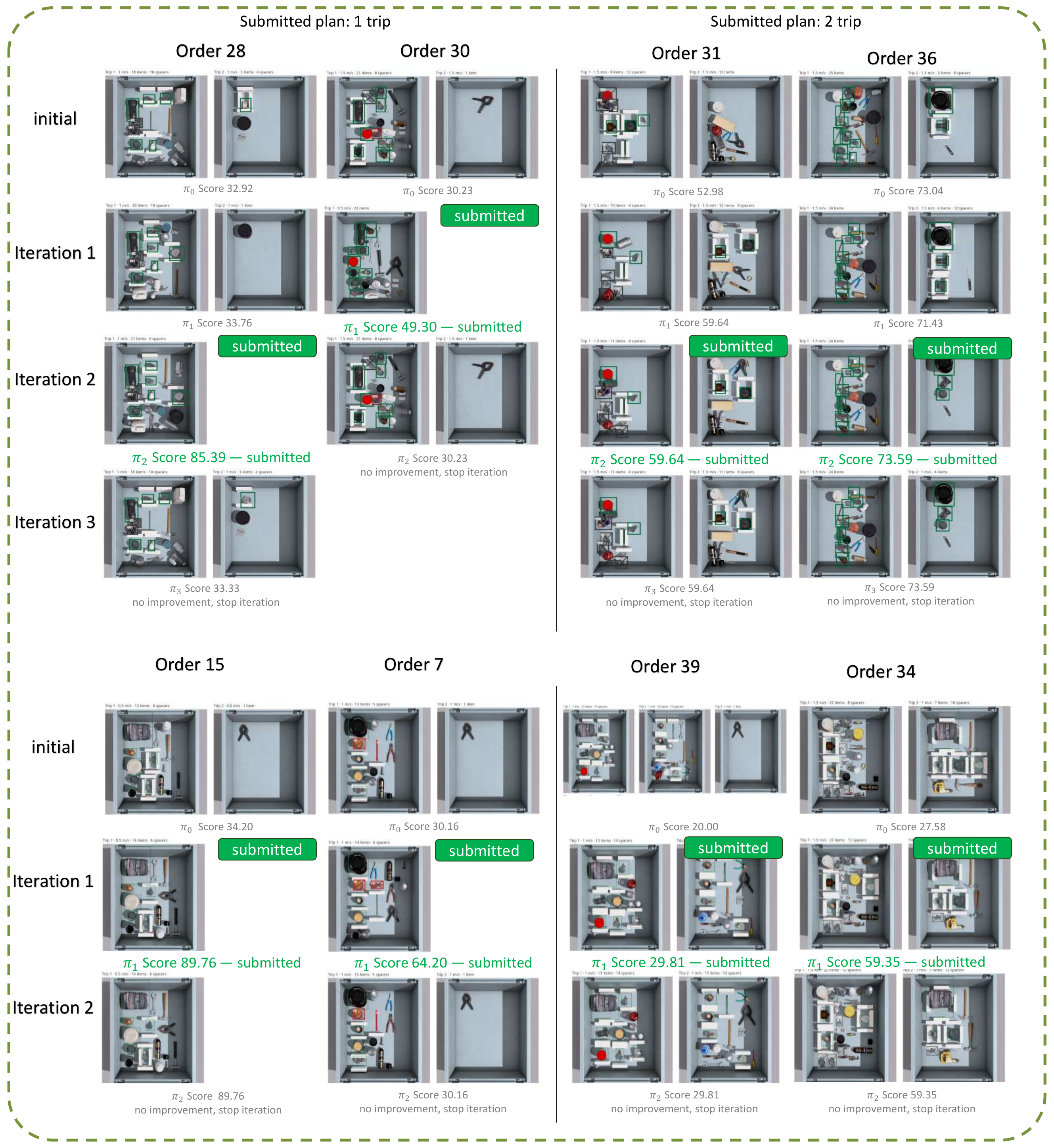}
  \caption{The eight refinement traces of Figure 8 of the main paper,
  reproduced at full width: for each order, the plan after each round, the
  execution score of every candidate, and the marker of the submitted plan.
  In orders 28, 30, 15, and 7 the submitted plans merge the draft into a
  single trip; in order 39 they consolidate three trips into two; in orders
  31, 36, and 34 every version keeps two trips. In every column the
  submitted plan is also the best executed candidate.}
  \label{fig:s2_traces}
\end{figure*}

\begin{table}[t]
\centering
\small
\caption{The complete typed-operation menu referenced in Section~4.1 and Section~4.3 of the
main paper.}
\label{tab:s2ops}
\setlength{\tabcolsep}{4pt}
\begin{tabular}{@{}p{0.25\columnwidth}p{0.25\columnwidth}p{0.42\columnwidth}@{}}
\hline
Operation & Acts on & Effect \\
\hline
Move an item & any item & move it to another trip, or to a new trailing trip \\
Change padding & one fragile item & switch it to one of the other placements \\
Change speed & one trip & set 0.5, 1.0, or 1.5~m/s, within the limit \\
Split a trip & an overloaded trip & repack it into two trips, arranged by
urgency, fragility, or packing fit \\
Merge trips & a tier's trailing 1 to 2 items & move them into an earlier trip \\
\hline
\end{tabular}
\end{table}

\section{Memory Write-Back}
\label{supp:writeback}

\subsection{What Is Written Back}
\label{supp:wbrecord}

The record written back at each decision (Section~4.4 of the main paper) stores the submitted plan together with its observed outcome as per-item damage and completion times, and nothing else; exactly one record is written per decision.

\subsection{Aggregation and Conflicts}
\label{supp:wbaggr}

Records accumulate at their addresses: several records may share one address, and the breakage-chance correction aggregates their outcomes statistically rather than replacing earlier entries. One record is written per decision, so records never duplicate each other within a decision. Figure S3 shows a snapshot of this net built from all 3{,}680 historical records: an edge joins a situation element and a plan element whenever they co-occurred in the same decision, and only the 31 associations with at least 986 co-occurrences are drawn.

\begin{figure}[t]
  \centering
  \includegraphics[width=\columnwidth]{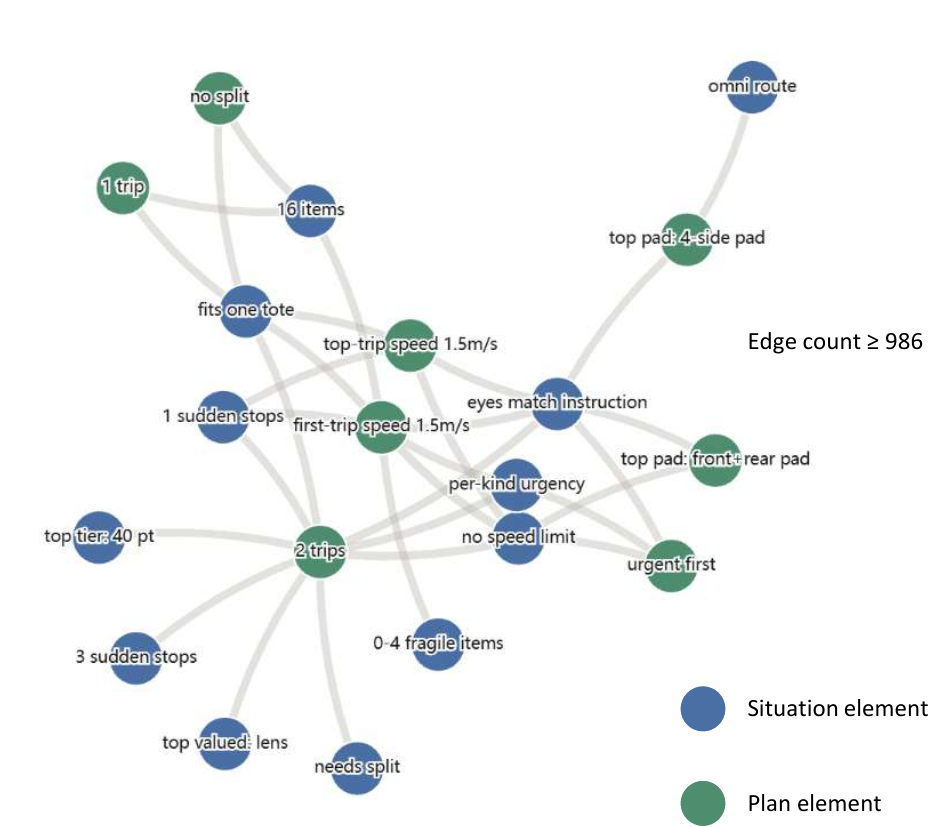}
  \caption{Experience network of the written-back memory. Blue nodes are situation
  elements and green nodes are plan elements; an edge joins a situation element and
  a plan element that co-occur in written episodes, and only associations with an
  edge count of at least 986 are shown. The full network contains 106 nodes and
  1{,}695 edges over 3{,}680 episodes.}
  \label{fig:s5_xnet}
\end{figure}

\subsection{How the Benefit of Addressed Write-Back Scales with Volume}
\label{supp:wbvol}

\begin{figure}[t]
\centering
\includegraphics[width=\columnwidth]{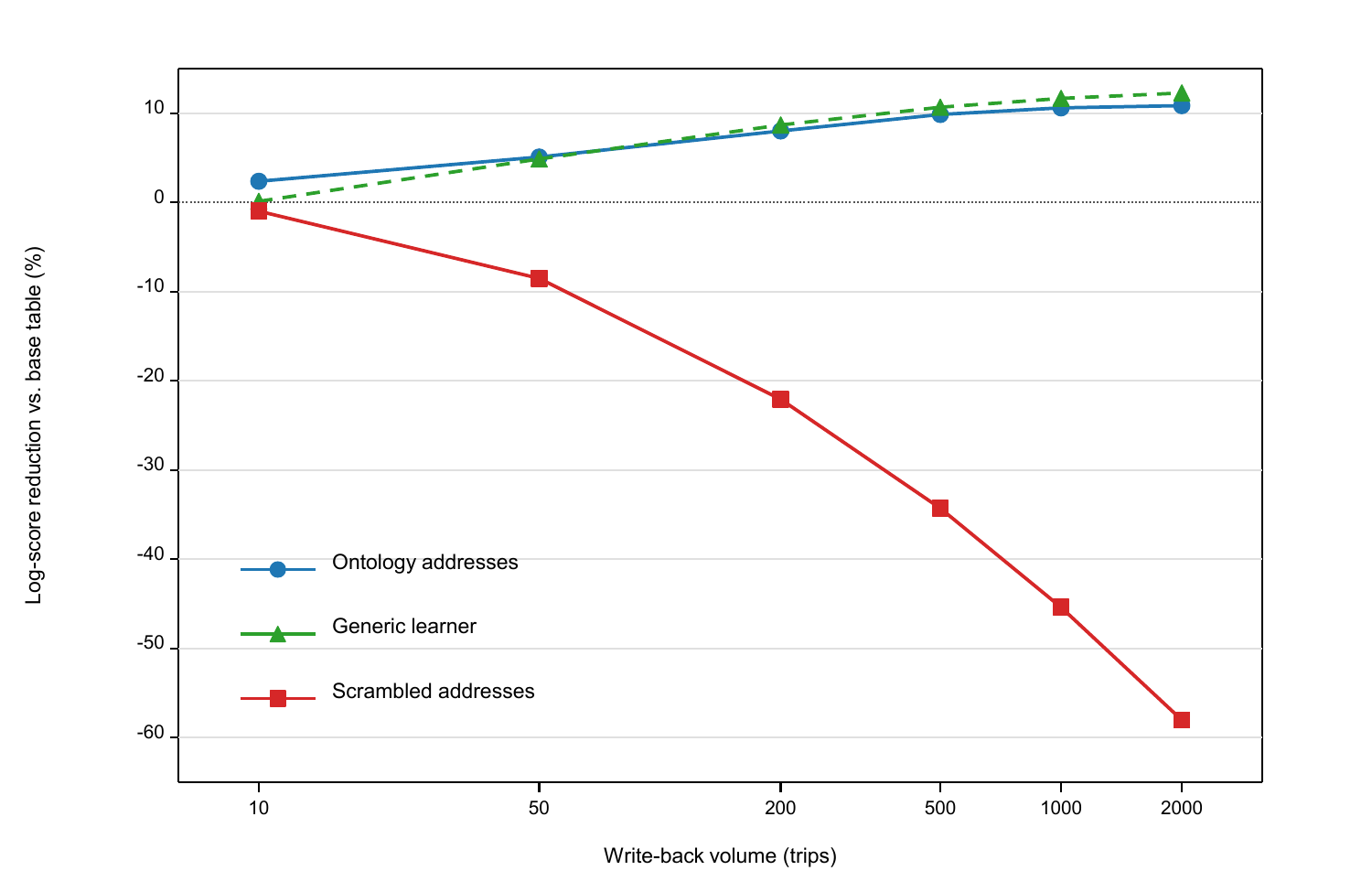}
\caption{Write-back ladder: reduction in the proxy's log score relative to the
base breakage-chance table, for write-back at ontology addresses, at scrambled
addresses, and into an unstructured generic learner, across write-back volumes
of 10 to 2{,}000 trips (ten random seeds).}
\label{fig:sladder}
\end{figure}

To measure how the benefit of ontology-addressed write-back grows with the amount of stored experience, we varied the write-back volume $k$ over 10, 50, 200, 500, 1{,}000, and 2{,}000 historical trips with ten random seeds; the unit is the trip rather than the decision, following the frozen ladder experiment of Table S1, and a decision may contribute more than one trip. Three encodings are compared: write-back at ontology addresses, write-back at scrambled addresses, and write-back into an unstructured generic learner. Prediction quality is the reduction in the proxy's log score relative to the base breakage-chance table, measured on held-out decisions. Addressed write-back improves prediction by $+2.37\%$, $+5.09\%$, $+8.01\%$, $+9.86\%$, $+10.60\%$, and $+10.85\%$ at the six volumes; scrambled addresses degrade prediction, from $-0.98\%$ at 10 trips to $-58.03\%$ at 2{,}000 trips; the generic learner reaches $+12.27\%$ at 2{,}000 trips and overtakes addressed write-back from the 200-trip tier onward (addressed stays ahead at 10 and 50 trips; Figure~\ref{fig:sladder}). The preregistered primary judgment at $k=50$ (generic minus addressed, ten seeds, bootstrap resampling) crosses zero, so the direction at small volumes remains undetermined; scrambling, by contrast, degrades prediction at every volume beyond 10. These are gains in prediction quality, not in submitted plans: on the planning test set, the system's batch score and per-decision mean differ by at most 0.01 with and without write-back (Table~2 of the main paper).

\begin{figure*}[t]
\centering
\includegraphics[width=\textwidth]{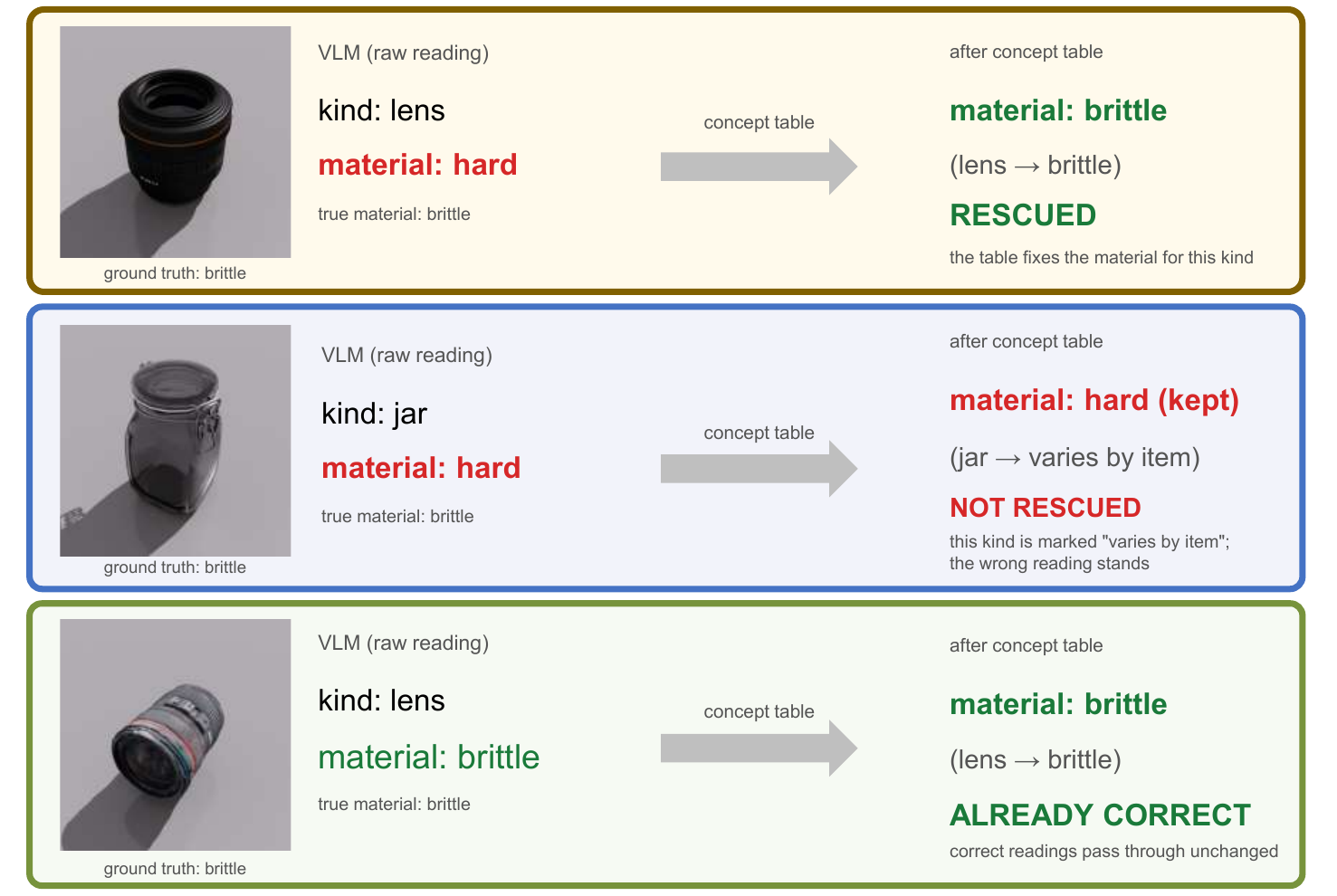}
\caption{Attribute reading for three example items of the same order (readings
by Qwen3-VL-8B-Instruct). Left: the item photograph the VLM sees. Middle: the
raw reading. Right: the reading after the concept table of Section 1.1. The
camera lens is rescued (its kind fixes the material); the jar is not (its kind
is marked as varying by item, so the wrong material stands); an already-correct
reading passes through unchanged.}
\label{fig:sreading}
\end{figure*}

\section{Additional Analyses}
\label{supp:extra}

\subsection{Settings of the Table 4 Comparison}
\label{supp:t4settings}

Table~4 of the main paper compares attribute readers on the planning test set. Its four Qwen rows re-evaluate the preregistered reading arms of the visual-correction experiment (Table~\ref{tab:s1frozen}) on the frozen 200-decision test set of Section~2.1: the VLM that reads the item photographs is replaced by Qwen3-VL-8B-Instruct or Qwen3-VL-32B-Instruct\footnote{Qwen3-VL Technical Report, arXiv preprint arXiv:2511.21631.}, which outputs a kind and a material for every item (Figure S5); the rows without correction keep these readings as they are, and the rows with correction pass them through the concept table of Section~1.1. All four rows share the same planner, the program-side planning pipeline (memory-selected start plan and revision, no planning-model calls), whereas the OntoGAME (full) row runs the full pipeline with the planning model; the four rows therefore isolate the attribute reader rather than reproduce the full system, and all plans are scored on the same 200 decisions under the same simulation protocol.

\subsection{How Far Correction Closes the Gap to Real Materials}
\label{supp:ceiling}

Two reference readings are evaluated under the same protocol on the same 200 decisions. The real-material reading, which gives every item its true material, reaches 55.05: this is the ceiling of what any reading can achieve with this planner. Like the four rows of Section 5.1, the ceiling is measured on the program-side pipeline without planning-model calls; it bounds the reading side and is not directly comparable with the full system of the main paper. A name-only reading, which receives each item's kind without any photograph, already reaches 53.20: for 23 of the 26 kinds the concept table fixes the material, so knowing the kind alone captures almost the whole ceiling. Against this ceiling, correction closes about 54\% of the raw-reading gap for Qwen-VL-8B (from 30.15 to 43.71 out of a gap of 24.90) and about 47\% for Qwen-VL-32B (from 37.98 to 46.01 out of a gap of 17.07).

\end{document}